\documentclass[sigconf]{acmart}
\usepackage[utf8]{inputenc}
\AtBeginDocument{%
  \providecommand\BibTeX{{%
    Bib\TeX}}}
    
\usepackage{bm}
\usepackage{makecell}
\usepackage{graphicx}
\usepackage{balance}
\usepackage{comment}
\usepackage{amsfonts}
\usepackage{hyperref}
\usepackage{algorithmic}
\usepackage{algorithm}
\usepackage{subcaption}
\usepackage{xspace}
\usepackage{boxedminipage}
\usepackage{diagbox}
\usepackage{multirow}
\usepackage{amsmath}
\usepackage{enumitem}
\usepackage{array}
\usepackage{mdframed}
\usepackage{tabularx}
\usepackage{mathrsfs}
\usepackage{footnote}
\usepackage{booktabs}
\usepackage{wrapfig}
\usepackage{url}
\usepackage{arydshln}
\usepackage{adjustbox}
\usepackage{soul}
\usepackage[table,xcdraw]{xcolor}
\usepackage{etoolbox}
\makeatletter
\patchcmd{\LT@start}{\vbox}{\setbox\z@\vbox}{}{}
\patchcmd{\LT@start}{\box\z@}{\box\z@}{}{}
\makeatother
\usepackage{rotating}
\usepackage{pdflscape}
\usepackage{float}
\usepackage{amsthm}
\theoremstyle{definition}
\newtheorem{definition}{Definition}
\newtheorem{theorem}{Theorem}

\makesavenoteenv{tabularx}
\makesavenoteenv{table}

\newcommand{\cmmnt}[1]{\ignorespaces}

\newcolumntype{L}[1]{>{\raggedright\let\newline\\\arraybackslash\hspace{0pt}}m{#1}}
\newcolumntype{C}[1]{>{\centering\arraybackslash}p{#1}}

\AtBeginDocument{%
  \providecommand\BibTeX{{%
    \normalfont B\kern-0.5em{\scshape i\kern-0.25em b}\kern-0.8em\TeX}}}

\newcommand{\algname}{LENS}

\copyrightyear{2027}
\acmYear{2027}
\setcopyright{cc}
\setcctype{by}
\acmConference[WSDM '27]{Proceedings of the Twentieth ACM International Conference on Web Search and Data Mining}{February 15--19, 2027}{Hong Kong, China}
\acmBooktitle{Proceedings of the Twentieth ACM International Conference on Web Search and Data Mining (WSDM '27), February 15--19, 2027, Hong Kong, China}
\acmDOI{10.1145/3862322.3863588}
\acmISBN{979-8-4007-3117-4/2027/02}

\acmSubmissionID{prp1495}

\begin{document}

\title{LENS: Learning an Ensemble of Normality Subspaces for Unsupervised Anomaly Detection}

\author{Myeongchun Kim}
\orcid{0009-0000-8032-6091}
\affiliation{%
  \department{Computer Science and Engineering}
  \institution{Korea University}
  \city{Seoul}
  \country{Republic of Korea}}
\email{myeongchun@korea.ac.kr}

\author{Susik Yoon}
\orcid{0000-0001-5596-4972}
\affiliation{%
\department{Computer Science and Engineering}
  \institution{Korea University}
  \city{Seoul}
  \country{Republic of Korea}}
\email{susik@korea.ac.kr}

\renewcommand{\shortauthors}{Myeongchun Kim \& Susik Yoon}

\begin{abstract}
Unsupervised anomaly detection is critical in real-world applications where labels are scarce, and dimensionality reduction has been widely employed. However, compressing data into a latent space may discard diverse aspects of normality, and existing ensemble methods do not explicitly address normality missed by a single space. This paper presents \algname{}, a \textit{boosting-based ensemble framework} that focuses subsequent latent spaces on data points with high reconstruction errors. \algname{} uses \textit{contribution-aware filtering} to exclude points that dominate individual latent spaces and \textit{reliability-aware weighting} to suppress points whose contributions are unstable across consecutive spaces. In comprehensive experiments on 57 datasets, \algname{} achieved higher average detection performance than the compared methods. It also trained in seconds and provided fast, memory-efficient inference by compressing its ensemble into a single interpretable scoring function whose inference cost is independent of ensemble size. The source code and supplementary material are available at \url{https://myeongchun.github.io/LENS/}.
\end{abstract}




\maketitle
\section{Introduction}
\subsection{Background and Motivation}
An anomaly is a data point whose characteristics deviate notably from those of the majority of data points, and it is a significant concern in the system of interest. Anomaly detection has been adopted in a wide range of web domains, from intrusion detection~\cite{NetworkADSurvey} and spam filtering~\cite{SpamSurvey} to fake news detection~\cite{FakeNewsSurvey} and anomalous behavior detection~\cite{SocialNetworkADSurvey}. In these applications, however, labels are rarely available at scale; thus \textit{unsupervised anomaly detection} (UAD), which operates on an unlabeled mixture of normal data points and anomalies, has become essential~\cite{AnomalySurvey}.

\begin{figure}[t]
\centering
\begin{subfigure}[b]{0.32\columnwidth}
\centering
\includegraphics[width=\linewidth]{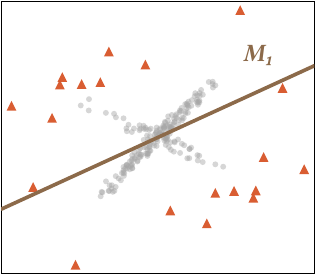}
\vspace{-0.40cm}
\caption{Single model.}
\label{fig:moti_single}
\end{subfigure}
\hfill
\begin{subfigure}[b]{0.32\columnwidth}
\centering
\includegraphics[width=\linewidth]{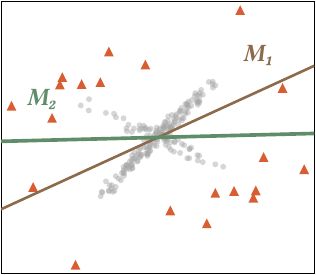}
\vspace{-0.40cm}
\caption{Adaptive boosting.}
\label{fig:moti_naive}
\end{subfigure}
\hfill
\begin{subfigure}[b]{0.32\columnwidth}
\centering
\includegraphics[width=\linewidth]{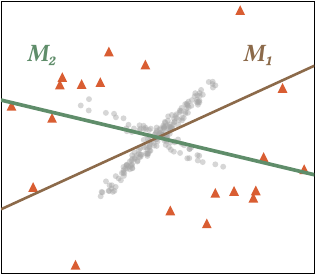}
\vspace{-0.40cm}
\caption{\algname{} (Ours).}
\label{fig:moti_lens}
\end{subfigure}
\vspace{-0.30cm}
\caption{A five-dimensional dataset with latent axes by PCA-based normality modeling.
(a) A single model captures only the dominant direction.
(b) error-driven adaptive boosting is distorted by a few noisy points or anomalies.
(c) \algname{} restores the latent space aligned with the normal data.}
\label{fig:motivation}
\vspace{-0.3cm}
\end{figure}

Dimensionality reduction has been studied for UAD, as it learns a low-dimensional representation, i.e., a \textit{latent space}, that captures the underlying structure of normality. Its effectiveness relies on the assumption that normal points constitute the majority and share common characteristics captured in the latent space, whereas rare anomalies deviate from them~\cite{AnomalySurvey}. Specifically, \textit{principal component analysis} (PCA)-based approaches have been adopted for their efficiency and interpretability~\cite{ShyuPCA, robustpca}, while autoencoder-based approaches have been explored to capture nonlinear structure~\cite{ARCUS, DONUT, DONE}.

Despite its effectiveness, dimensionality reduction suffers from \textit{information loss}, since part of the raw information is inevitably discarded when the input is compressed into a single latent space. Prior work has attempted to mitigate this loss by augmenting the latent representation with reconstruction error features~\cite{DAGMM}. However, diverse aspects of normality residing in the lost information remain inaccessible from a single latent space, motivating studies on ensembles of multiple latent spaces to capture normality from different perspectives~\cite{RandNet, BAE}.

Among ensemble strategies, boosting~\cite{adaboost} is of particular interest, as it trains models sequentially, with each model placing greater emphasis on the errors of its predecessors. This sequential dependency makes boosting particularly appealing for recovering the normality missed by preceding latent spaces. We therefore \textit{revisit boosting} for dimensionality reduction-based UAD.

Boosting has been widely used for supervised classification~\cite{adaboost, xgboost, catboost}, where ground-truth labels guide successive models to collectively reduce errors. In dimensionality reduction-based UAD, where anomaly labels are unavailable, prior work used reconstruction error to guide successive models instead~\cite{BAE}. However, reconstruction error merely indicates how poorly a data point is reconstructed from the current latent space, conflating missed normality with true abnormality. Consequently, a standard adaptive boosting approach~\cite{adaboost.r} may distort the latent space by pulling it toward a few high-error points, as illustrated in Figure~\ref{fig:moti_naive}. 
Our goal is thus to exploit high-error points not as individual targets to fit, but as \textit{collective evidence} of normality missed by preceding latent spaces.

\subsection{Main Idea}
Note that, as with captured normality, missed normality consists of characteristics shared by many normal points. Points that strongly shape the current latent space can hinder the discovery of a new latent space that captures the missed normality, regardless of whether they are normal or anomalous. Conversely, even anomalous points are unlikely to interfere if they contribute little to the current latent space. Thus, our main idea is to quantify each point's contribution to a latent space and use it to regulate the boosting process, rather than relying solely on reconstruction error.

Specifically, we define the \textit{latent contribution score} of a data point as its relative contribution to a latent space. Dimensionality reduction constructs a latent space by minimizing reconstruction error or, equivalently, by maximizing the variance retained in the latent space~\cite{PCAAE}. Accordingly, the contribution of a data point to a latent space can be quantified by how much of the retained variance it accounts for. The latent contribution score is evaluated within the latent space, whereas reconstruction error is derived from its orthogonal residual subspace; hence, the two quantities provide complementary views about each data point.

To realize this idea, we propose a novel UAD framework, \textbf{\algname{}} (\textul{L}earning an \textul{E}nsemble of \textul{N}ormality \textul{S}ubspaces). Notably, \algname{} uses PCA, the simplest dimensionality reduction method, as its base model, yet achieves state-of-the-art performance. Before learning each new model, \algname{} increases the sampling weights of high-error data points, encouraging subsequent latent spaces to capture normality missed by the latent space of preceding models. To regulate the boosting process so that it learns distinct yet effective latent spaces, as illustrated in Figure~\ref{fig:moti_lens}, \algname{} measures each data point's contribution to the current latent space using the latent contribution score and employs two novel techniques:
\begin{itemize}[leftmargin=10pt, noitemsep]
\vspace{-0.1cm}
\item \emph{\textul{Contribution-aware filtering}}: Since the shared characteristics are exhibited by many data points, no single data point should govern the construction of a latent space. \algname{} therefore filters out data points in descending order of their scores until the cumulative score reaches a threshold, counting the data points already filtered out toward the cumulative score so that the filtering does not descend toward the data points with smaller contributions.
\item \emph{\textul{Reliability-aware weighting}}: Since the shared characteristics persist across latent spaces, a data point that has contributed to capturing them is expected to retain a comparable score. \algname{} therefore measures the change in each data point's score across consecutive latent spaces and reduces the sampling weights of those whose scores change substantially, so that boosting is driven by the contributions that persist.
\end{itemize}

\subsection{Highlights}
In summary, the main contributions of this paper are as follows:
\begin{itemize}[leftmargin=10pt, noitemsep]
\item We formulate dimensionality reduction-based UAD as a \textit{boosting problem} for recovering missed normality. To the best of our knowledge, this is the first work to jointly exploit reconstruction error and latent contribution for boosting-based UAD.
\item We propose \algname{}, which regulates error-based boosting through \textit{contribution-aware filtering} and \textit{reliability-aware weighting} to construct diverse normality subspaces with simple PCA models. The ensemble can be merged losslessly into a single scoring function, enabling efficient and interpretable inference with a computational cost independent of ensemble size.
\item We conduct comprehensive experiments on 57 datasets~\cite{adbench}, where \algname{} achieves the highest average AUROC of 75.76\% and AUPRC of 35.65\% among 15 baselines.
\end{itemize}
\section{Related Work}
\label{sec:related_works}
\subsection{Classical UAD Methods}
\label{sec:classical}
Classical UAD methods characterize normality through proximity, local density, or global location and scatter in the input space.
kNN~\cite{knn} ranks each data point by the distance to its $k$-th nearest neighbor, regarding points with sparser neighborhoods as anomalies, while LOF~\cite{LOF} detects anomalies by comparing the local density of a data point with that of its neighbors. MCD~\cite{MCD} estimates the location and the scatter of the data from the subset least affected by anomalies, and scores each data point by its robust Mahalanobis distance based on these estimates. 
Although these methods are successful for low-dimensional data, their effectiveness degrades as the dimensionality and the complexity of the data increase, since distances are measured directly in the input space~\cite{deepadreview}.

\subsection{Dimensionality Reduction-based UAD Methods}
\label{sec:DR-AD}
Dimensionality reduction methods learn a low-dimensional latent space, typically by maximizing retained variance or minimizing reconstruction errors. For UAD, these methods assume that normal points and anomalies exhibit different characteristics in the latent space, with PCA~\cite{PCA} and autoencoders~\cite{autoencoder} serving as standard backbones. PCC~\cite{ShyuPCA} uses the eigenvalue-normalized projection distance, computed separately on the major and minor components to capture both extreme values and deviations from the correlation structure. Robust PCA~\cite{robustpca} decomposes a data matrix into a low-rank component and a sparse component via convex optimization.

Deep-learning-based dimensionality reduction methods have also been explored to capture nonlinear structures in data. VAE~\cite{VAE} models the latent space as a probability distribution and scores a data point by its reconstruction probability. DDAE~\cite{DDAE} integrates contrastive learning and the stepwise noise scheduling of diffusion models into a denoising autoencoder, while REPEN~\cite{REPEN} learns a low-dimensional representation tailored to a subsequent distance-based detector. Despite their effectiveness, these methods, whether linear or nonlinear, rely on a single latent space and thus may leave some aspects of normality uncaptured.

\subsection{Ensemble-based UAD Methods}
\label{sec:E-AD}
Ensemble methods aggregate the decisions of multiple base models, combining complementary views of normality into a single anomaly score. In most of these methods, diversity among the base models is induced at random. FeatureBagging~\cite{featurebagging} trains multiple LOF detectors on randomly selected subsets of features, and iForest~\cite{IF} isolates anomalies by random splits in decision trees. DIF~\cite{DIF} applies iForest to the feature spaces generated by randomly initialized neural networks, while LODA~\cite{loda} averages the log-probabilities of one-dimensional histograms built on sparse random projections. ADERH~\cite{ADERH} averages the isolation signals of hyperspheres formed from randomly paired points.

Dimensionality reduction has also been combined with ensembles. RandNet~\cite{RandNet} employs an ensemble of randomly connected autoencoders, so that the resulting latent spaces differ in their connection structures. BAE~\cite{BAE} instead adopts a boosting-inspired reweighting scheme, but reverses its conventional scheme by assigning higher sampling weights to the data points with low reconstruction errors rather than to those that the preceding models fail to fit. Consequently, neither approach explicitly constructs subsequent latent spaces to recover the normality missed by preceding ones, leaving such missed normality unaddressed.
\section{Preliminaries}
\label{sec:preliminaries}
\subsection{Problem Setting}
\label{sec:problem_setting}
Given an unlabeled dataset $\mathcal{D}=\{x_i\}_{i=1}^n$ consisting of a normal set $\mathcal{D}_{\mathrm{normal}}$ that originates from an underlying distribution $X_{\mathrm{normal}}$ and an anomaly set $\mathcal{D}_{\mathrm{anomaly}}$, for which no underlying distribution can be assumed, an anomaly detection model calculates the anomaly score $AS(x_i)$ of each data point $x_i \in \mathcal{D}$ without a label. The goal is to learn such an anomaly score function, where a higher score indicates that $x_i$ is more likely to be an anomaly.

\subsection{Principal Component Analysis (PCA)}
\label{sec:PCA}
For $\mathcal{D}$ with $x_i \in \mathbb{R}^d$, let $\bar{x}$ be the sample mean and $\Sigma$ be the sample covariance matrix. PCA replaces the original variables with their linear combinations, termed \textit{principal components}, obtained as the pairwise orthogonal unit eigenvectors of $\Sigma$. Letting $V = [v_1, \ldots, v_k]$ be the $k$ eigenvectors corresponding to the $k$ largest eigenvalues $\{\lambda_1, \ldots, \lambda_k\}$, they span the \textit{principal subspace}, whose orthogonal complement is the \textit{residual subspace}.

A data point $x_i$ is projected onto the principal subspace as $z_i = V^\top (x_i - \bar{x})$, which we refer to as its \textit{latent representation}, and the reconstruction error, measured in the residual subspace, is
\begin{equation}
\label{eq:recon_error}
e^{\mathrm{raw}}_i = \|(I - VV^\top)(x_i - \bar{x})\|_2^2,
\end{equation}
which is widely used as the anomaly score in unsupervised anomaly detection. 
The squared Mahalanobis distance of $z_i$ is
\begin{equation}
\label{eq:mahalanobis}
D_M(z_i)^2 = z_i^\top \Lambda^{-1} z_i = \sum_{j=1}^{k} \frac{z_{i,j}^2}{\lambda_j},
\end{equation}
where $\Lambda = \mathrm{diag}(\lambda_1, \ldots, \lambda_k)$ and $z_{i,j}$ denotes the $j$-th entry of $z_i$. Each direction is normalized by its variance so that the contributions along different principal directions become comparable.

The two quantities are thus measured in subspaces orthogonal to each other. While $e^{\mathrm{raw}}_i$ indicates how much of $x_i$ is left unexplained by the principal subspace, $D_M(z_i)^2$ indicates the variance-normalized magnitude of $x_i$ within the principal subspace.

When the data points are given the sampling weights $w_i$ summing to one, $\bar{x}$ and $\Sigma$ are replaced with their weighted counterparts, $\sum_i w_i x_i$ and $\sum_i w_i (x_i-\bar{x})(x_i-\bar{x})^\top$, and the resulting model is referred to as a weighted PCA.

\begin{table}[t]
  \centering
  \small
  \caption{Key notations used in this paper.}
  \vspace{-0.3cm}
  \label{tab:notation}
  \begin{tabular}{@{}cl@{}}
    \toprule
    Notation & Description \\
    \midrule
    $M_t$ & the $t$-th PCA model \\
    $\bar{x}_t$ & the weighted mean of $\mathcal{D}$ with $w_{t,i}$ \\
    $V_t$ & the principal directions spanning the latent space of $M_t$ \\
    $k_t$ & the dimensionality of the latent space of $M_t$ \\
    $e_{t,i}$ & the relative reconstruction error of $M_t$ on $x_i$ \\
    $\ell_{t,i}$ & the latent contribution score of $x_i$ in the latent space of $M_t$ \\
    $w_{t,i}$ & the sampling weight of $x_i$ to construct $M_t$ \\
    \bottomrule
  \end{tabular}
  \vspace{0.3cm}
\end{table}

\subsection{Adaptive Boosting for Regression}
\label{sec:adaboost}
AdaBoost.R2~\cite{adaboost.r} extends AdaBoost~\cite{adaboost} to regression, where the adjustment depends on the magnitude of a continuous error rather than a binary indicator of misclassification.

Given the sampling weights $w_{t,i}$ summing to one, the raw error $e^{\mathrm{raw}}_{t,i}$ of the $t$-th model on each data point is first normalized by the largest one over the dataset,
\begin{equation}
\label{eq:rel_e}
    e_{t, i} = \frac{e^{\mathrm{raw}}_{t, i}}{\max_{j} e^{\mathrm{raw}}_{t, j}},
\end{equation}
so that the relative error $e_{t,i}$ lies in $[0,1]$ regardless of the scale of the raw errors. The average loss $\epsilon_t$ of the model is then defined as the weighted sum of the relative errors,
\begin{equation}
\label{eq:epsilon}
\epsilon_t=\sum_{i=1}^n w_{t, i} \cdot e_{t, i},
\end{equation}
which takes a smaller value as the model fits the data points with higher sampling weights better. The average loss is converted into the confidence $\beta_t$ of the model,
\begin{equation}
\label{eq:beta}
\beta_t= \frac{\epsilon_t}{1-\epsilon_t},
\end{equation}
which quantifies the model's performance and controls the sampling adjustment for the next model. The sampling weight of each data point is then updated with $\beta_t$ raised to the power determined by its relative error,
\begin{equation}
\label{eq:weight_update}
w_{t+1, i} = w_{t, i} \cdot \beta_t^{1-e_{t, i}},
\end{equation}
where the exponent decreases as the relative error grows, and the data points that the model fails to fit thus retain relatively higher weights. The updated weights are normalized to sum to one.

This process is repeated until $N$ models are constructed, unless $\epsilon_t$ reaches $1/2$ and hence $\beta_t \geq 1$, in which case the update no longer favors the data points with larger errors and boosting terminates. Each model is finally assigned the model weight $\alpha_t = \log(1/\beta_t)$, so that models with smaller average losses on their sampling weight distributions receive higher ensemble weights.
\begin{figure*}[t]
    \centering
    \includegraphics[width=\textwidth]{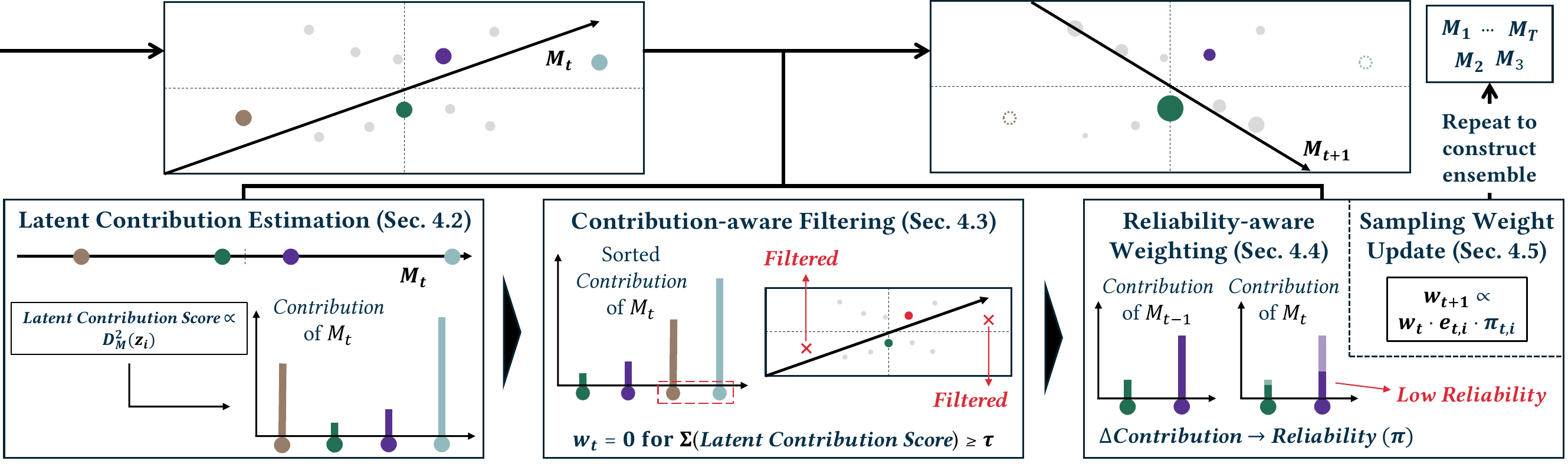}
        \vspace{-0.7cm}
    \caption{Overview of the training procedure of \algname{}.}
    \label{fig:overview}
    \vspace{-0.2cm}
\end{figure*}

\section{The \algname{} Framework}
\subsection{Overview}
\newlength{\oldtextfloatsep}\setlength{\oldtextfloatsep}{\textfloatsep}
\setlength{\textfloatsep}{5pt}
\algname{} is an unsupervised anomaly detection framework that constructs a boosting ensemble of PCA latent spaces, whose overall procedure is illustrated in Figure~\ref{fig:overview} and outlined in Algorithm~\ref{alg:overview}.

After initializing the sampling weights to $1/n$, \algname{} fits a weighted PCA model that retains the principal directions accounting for the proportion $r$ of the variance rather than a fixed number of them (Line~\ref{alg:fit}). At each of at most $N$ iterations, \algname{} regulates the boosting process with two key techniques. It first computes the \textit{latent contribution score} of each data point in the current latent space (Line~\ref{alg:contribution}), and \textit{contribution-aware filtering} excludes the most dominant points from subsequent sampling so that they do not distort the construction of the following latent spaces (Line~\ref{alg:filter}). \textit{Reliability-aware weighting} then compares each data point's score with that in the preceding latent space and regards a smaller change as evidence that its contribution is supported by the structure shared across the latent spaces (Line~\ref{alg:reliability}). The sampling weights are updated according to the reconstruction errors together with these two regulating factors and normalized (Lines~\ref{alg:update}--\ref{alg:normalize}), after which the next latent space is constructed. The final anomaly score is obtained as the weighted sum of the reconstruction errors across the models (Line~\ref{alg:detection}).

\begin{algorithm}[t]
\caption{Overall Procedure of \algname{}}
\label{alg:overview}
\begin{algorithmic}[1]
\small
\REQUIRE $\mathcal{D}$, target explained variance $r$, filtering threshold $\tau$, reliability scale $\rho$, maximum number of models $N$
\ENSURE $AS(x_i)$ for each $x_i \in \mathcal{D}$
\STATE \algorithmiccomment{Assignments indexed by $i$ apply to all $x_i \in \mathcal{D}$}
\STATE Initialize $w_{1,i} \leftarrow 1/n$; $\mathcal{F}_0 \leftarrow \emptyset$; $\ell_0 \leftarrow \emptyset$; $T \leftarrow N$;
\FOR{$t=1$ \textbf{to} $N$}
    \STATE \algorithmiccomment{{\color{blue}{\sc 1. Latent Contribution Estimation}}}
    \STATE Fit weighted PCA $M_t$ on $\mathcal{D}$ with $w_{t,i}$ and target explained variance $r$; \label{alg:fit}
    \STATE $z_{t,i} \leftarrow V_t^{\top}(x_i-\bar{x}_t)$ and $e^{\mathrm{raw}}_{t,i} \leftarrow \|(I-V_tV_t^{\top})(x_i-\bar{x}_t)\|_2^2$; \label{alg:score}
    \STATE $\ell_{t,i} \leftarrow D_M(z_{t,i})^2 / \sum_{j=1}^{n} D_M(z_{t,j})^2$; \label{alg:contribution}
    \STATE \algorithmiccomment{{\color{blue}{\sc 2. Boosting Regulation}}}
    \STATE $\mathcal{F}_t \leftarrow$ \textsc{Contribution-aware Filtering}$(\ell_t,\mathcal{F}_{t-1},\tau)$; \label{alg:filter}
    \STATE $\pi_{t,i} \leftarrow$ \textsc{Reliability-aware Weighting}$(\ell_t,\ell_{t-1},\rho)$; \label{alg:reliability}
    \STATE \algorithmiccomment{{\color{blue}{\sc 3. Ensemble Construction}}}
    \STATE $e_{t,i} \leftarrow \min\!\left(e^{\mathrm{raw}}_{t,i} / \max_{x_j \in \mathcal{D}\setminus\mathcal{F}_t} e^{\mathrm{raw}}_{t,j},\,1\right)$;
    \STATE $\epsilon_t \leftarrow \sum_{i=1}^{n} w_{t,i}e_{t,i}$; $\beta_t \leftarrow \sqrt{\epsilon_t/(1-\epsilon_t)}$;
    \IF{$\beta_t \geq 1$}
        \STATE Retain $M_1,\ldots,M_{\max(1,t-1)}$; $T \leftarrow \max(1,t-1)$; \textbf{break};
    \ENDIF
    \STATE $w_{t+1,i} \leftarrow w_{t,i}\beta_t^{\,1-e_{t,i}}\pi_{t,i}$; set $w_{t+1,i}\leftarrow 0$ for $x_i\in\mathcal{F}_t$; \label{alg:update}
    \STATE Normalize $w_{t+1,i}$ to sum to one; \label{alg:normalize}
\ENDFOR
\STATE \algorithmiccomment{{\color{blue}{\sc 4. Anomaly Detection}}}
\STATE $\alpha_t \leftarrow \log(1/\beta_t)/\sum_{s=1}^{T}\log(1/\beta_s)$ for $t=1,\ldots,T$;
\RETURN $AS(x_i)=\sum_{t=1}^{T}\alpha_t e^{\mathrm{raw}}_{t,i}$; \label{alg:detection}
\end{algorithmic}
\end{algorithm}

\subsection{Latent Contribution Estimation}
\label{sec:contribution}
The reconstruction error indicates only how poorly the current latent space explains each data point, and carries no information on how much the point can influence the construction of a subsequent latent space. Such influence is instead characterized within the latent space itself, which is orthogonal to the subspace in which the error is measured, so that the two quantities provide complementary views of each data point. \algname{} therefore quantifies this influence with the \textit{latent contribution score}, on which the two regulating components in Sections~\ref{sec:filtering} and \ref{sec:reliability} are built.

Given the latent space of $M_t$, the potential contribution of a data point $x_i$ is characterized by how much of the retained variance it accounts for, measured by the magnitude of its latent representation along each principal direction relative to the variance retained along it. A data point with a larger relative magnitude therefore has a greater potential contribution to a subsequent latent space, and this quantity reduces to the squared Mahalanobis distance, as formulated in Proposition~\ref{prop:contribution}.

\begin{proposition}
\label{prop:contribution}
{\sc (Latent Contribution)} Given the latent space of $M_t$, the potential contribution of a data point $x_i$ is characterized by its variance-normalized magnitude along the principal directions, which is equivalent to the squared Mahalanobis distance of $z_{t,i}$:
\begin{equation}
D_M(z_{t,i})^2
=
\sum_{j=1}^{k_t}
\frac{z_{t,i,j}^2}{\lambda_{t,j}}.
\end{equation}
\end{proposition}

\begin{proof}
The squared coordinate $z_{t,i,j}^2$ measures the squared magnitude of $x_i$ along the $j$-th principal direction. Normalizing it by its variance $\lambda_{t,j}$ and summing over all retained directions gives
\begin{equation}
\sum_{j=1}^{k_t}\frac{z_{t,i,j}^2}{\lambda_{t,j}}
=
z_{t,i}^{\top}\Lambda_t^{-1}z_{t,i}
=
D_M(z_{t,i})^2,
\end{equation}
where $\Lambda_t$ is the latent covariance matrix.
\end{proof}

Once the latent space has been constructed, we evaluate the squared Mahalanobis distance without explicitly reusing the sampling weights used in its construction, so that the score reflects the potential contribution of a data point rather than the one realized under the current sampling weights. Normalizing it over all data points yields the \textit{latent contribution score}, which measures each data point's relative potential contribution.

\begin{definition}
\label{def:contribution_score}
({\sc Latent Contribution Score}) Given a data point $x_i$, the \textit{latent contribution score} $\ell_{t,i}$ of $x_i$ in the latent space of $M_t$ is defined as
\begin{equation}
\ell_{t,i} = \frac{D_M(z_{t,i})^2}{\sum_{j=1}^{n} D_M(z_{t,j})^2}.
\end{equation}
\vspace{-0.4cm}
\hfill$\square$
\end{definition}

\subsection{Contribution-aware Filtering}
\label{sec:filtering}
Boosting increases the sampling weights of the data points with high reconstruction errors, aiming to represent the normality that has not yet been captured in the subsequent latent spaces. Simply raising the weights of data points with a large latent contribution score, however, may allow them to dominate the construction of the subsequent latent spaces. \textit{Contribution-aware filtering} therefore excludes such data points, so that the characteristics shared among those with high reconstruction errors are effectively captured.

The filtered set is carried forward across iterations so that the data points identified as dominant remain excluded from the construction of subsequent latent spaces. However, previously filtered points are still ranked by their current latent contribution scores, and their scores are included in the cumulative sum. As a result, points that remain dominant continue to count toward the threshold, which helps retain data points that may be needed to capture aspects of normality missed by earlier latent spaces.

All data points in $\mathcal{D}$, including those already in $\mathcal{F}_{t-1}$, are sorted by decreasing latent contribution score at iteration $t$.
Let $x_{(1)}, \ldots, x_{(n)}$ be the sorted points, and $\ell_{t,(1)} \geq \cdots \geq \ell_{t,(n)}$. Contribution-aware filtering then selects the smallest set of top-ranked points whose scores sum to at least $\tau$ and takes the union of this set with $\mathcal{F}_{t-1}$,

\begin{equation}
\label{eq:filtered_set}
m_t = \min\left\{ m \;\middle|\; \sum_{j=1}^{m} \ell_{t,(j)} \geq \tau \right\},
\quad
\mathcal{F}_t = \mathcal{F}_{t-1} \cup \{x_{(1)}, \ldots, x_{(m_t)}\},
\end{equation}
where the sampling weights of the data points in $\mathcal{F}_t$ are set to zero.

The number of filtered data points is adaptively determined by how the contribution is distributed over the dataset, and the more it is concentrated on a few data points, the fewer of them are filtered. In the special case where $\ell_t$ is uniform over the data points, approximately a proportion $\tau$ of the data points is filtered, which means that $\tau$ serves as the upper bound on that proportion. We thus recommend setting $\tau$ to a level at which the shared characteristics are still captured even when that proportion is removed.

\subsection{Reliability-aware Weighting}
\label{sec:reliability}
Since the normal points originate from the same underlying distribution $X_{\mathrm{normal}}$ (Section~\ref{sec:problem_setting}), the characteristics they share persist across consecutive latent spaces. Accordingly, data points aligned with such shared directions tend to exhibit smaller changes in their \textit{latent contribution scores} across consecutive latent spaces, whereas data points that are only partially aligned or unaligned with the shared directions can deviate substantially from this common behavior. Exploiting this property, \algname{} converts the change in the \textit{latent contribution score} into the \textit{reliability} of each data point, so that the data points behaving more consistently across the latent spaces are given greater influence in the boosting process.

The change in latent contribution score is measured relative to the score at the preceding model, so that it reflects how much the contribution has changed rather than how large it is,
\begin{equation}
\label{eq:contribution_change}
\Delta \ell_{t,i} = \frac{\ell_{t,i}-\ell_{t-1,i}}{\ell_{t-1,i}+\delta},
\end{equation}
where $\delta = 0.1/n$ is a small constant for numerical stability. 

Since the amount of change differs across the latent spaces, the magnitude of each data point's change is compared with the median magnitude of the changes at $M_t$.
\begin{definition}
\label{def:reliability}
({\sc Latent Contribution Reliability}) Given a data point $x_i$, the \textit{reliability} $\pi_{t,i}$ of $x_i$ at $M_t$ is defined as
\begin{equation}
\label{eq:reliability}
\pi_{t,i} = \exp\left(-\frac{|\Delta \ell_{t,i}|}{\rho \cdot \mathrm{median}_j\left(|\Delta \ell_{t,j}|\right)}\right),
\end{equation}
where a larger $\rho$ yields a slower decay of the reliability. For $M_1$, we set $\pi_{1,i}=1$ for all $i$, as no preceding model is available.
\hfill$\square$
\end{definition}

The reliability is multiplied when the sampling weights are updated, so that \algname{} reduces the influence of the data points whose contributions are less supported and proceeds with boosting on those supported by the shared normality.

\subsection{Sampling Weight Update}
\label{sec:weight_update}
The sampling weight update for constructing the ensemble follows the mechanism of AdaBoost.R2~\cite{adaboost.r} described in Section~\ref{sec:adaboost}. \algname{} incorporates \textit{contribution-aware filtering} and \textit{reliability-aware weighting}, and updates the sampling weights as follows.

The raw reconstruction errors are normalized by the largest one over the data points that are not filtered, rather than over the entire dataset as in Equation~\ref{eq:rel_e}, so that the filtered data points do not determine the scale of the relative errors,
\begin{equation}
\label{eq:rel_e_filtered}
e_{t,i} = \min\left(\frac{e^{\mathrm{raw}}_{t,i}}
{\max_{x_j \in \mathcal{D} \setminus \mathcal{F}_t} e^{\mathrm{raw}}_{t,j}},\; 1\right),
\end{equation}
where the relative errors are clipped at one, as a filtered data point may have a larger raw error than any of the remaining ones.

Since the average loss $\epsilon_t$ in Equation~\ref{eq:epsilon} is small in unsupervised anomaly detection, where the normal points constitute the majority and their reconstruction errors are concentrated near zero, we regularize the confidence $\beta_t$ in Equation~\ref{eq:beta} by taking its square root,
\begin{equation}
\label{eq:beta_sqrt}
\beta_t = \sqrt{\frac{\epsilon_t}{1-\epsilon_t}}.
\end{equation}
A small $\epsilon_t$ yields a small $\beta_t$, which makes the weights of the data points with high reconstruction errors grow relatively excessively compared to the others, and the square root moderates this factor to stabilize the change in the sampling weights.

The reliability $\pi_{t,i}$ is multiplied when the weights are updated,
\begin{equation}
\label{eq:weight_update_lens}
w_{t+1,i} = w_{t,i} \cdot \beta_t^{\,1-e_{t,i}} \cdot \pi_{t,i},
\end{equation}
where the weights of the data points in $\mathcal{F}_t$ are set to zero and the remaining weights are normalized to sum to one.
The subsequent model $M_{t+1}$ is then constructed on the updated sampling weights, and the dimensionality of its latent space is determined from the resulting eigenvalues as the smallest one accounting for the proportion $r$ of the variance,
\begin{equation}
\label{eq:latent_dim}
k_{t+1} = \min\left\{ k \;\middle|\;
\frac{\sum_{j=1}^{k} \lambda_{t+1,j}}{\sum_{j=1}^{d} \lambda_{t+1,j}} \geq r
\right\}.
\end{equation}

By retaining the proportion $r$ of the variance rather than a fixed dimensionality, each latent space preserves a comparable amount of information throughout the boosting process without any labels. This process is repeated until at most $N$ models are constructed, unless $\beta_t \geq 1$, in which case boosting no longer proceeds. We denote by $T$ the number of models constructed.

\subsection{Anomaly Detection}
\label{sec:detection}
The anomaly score of a data point $x_i$ given by each model $M_t$ is its reconstruction error, which indicates how much the model fails to account for $x_i$,
\begin{equation}
\label{eq:model_score}
AS_t(x_i) = e^{\mathrm{raw}}_{t,i}.
\end{equation}

Once the ensemble is constructed by repeating the preceding process, the final anomaly score is obtained by aggregating the scores of all the models. Each model is weighted by its model weight $\alpha_t$, which is obtained from the confidence $\beta_t$,
\begin{equation}
\label{eq:model_weight}
\alpha_t = \frac{\log(1/\beta_t)}{\sum_{s=1}^{T} \log(1/\beta_s)},
\end{equation}
where a model with a higher confidence in the boosting process, that is, a smaller $\beta_t$, contributes more to the final anomaly score.
\begin{definition}
\label{def:anomaly_score}
({\sc Anomaly Score}) Given a data point $x_i$, its \textit{anomaly score} $AS(x_i)$ is defined as the weighted sum of the anomaly scores given by all the models in the ensemble,
\begin{equation}
AS(x_i) = \sum_{t=1}^{T} \alpha_t \cdot AS_t(x_i).
\end{equation}
\vspace{-0.2cm}
\hfill$\square$
\end{definition}

\section{Theoretical Analysis}
\label{sec:analysis}
\subsection{Lossless Ensemble Compression}
\label{sec:interpretation}
Although the anomaly score of a single PCA can be interpreted as the squared distance from a data point to its latent space, aggregating the scores of $T$ latent spaces not only obscures interpretability but also requires every model to be executed during scoring. \algname{} resolves both issues by compressing the ensemble into a single quadratic function without any loss, which we refer to as \textit{lossless ensemble compression} (LEC).
\begin{theorem}
\label{thm:quad}
Given an ensemble $\{M_1, \ldots, M_T\}$ and the corresponding model weights $\{\alpha_1, \ldots, \alpha_T\}$, the anomaly score $AS(x_i)$ of a data point $x_i$ can be written as a quadratic function,
\begin{equation}
\label{eq:quad_score}
AS(x_i) = x_i^{\top} C x_i + 2 q^{\top} x_i + s,
\end{equation}
where $C = \sum_{t=1}^{T} \alpha_t R_t$, $q = -\sum_{t=1}^{T} \alpha_t R_t \bar{x}_t$, and $s = \sum_{t=1}^{T} \alpha_t \bar{x}_t^{\top} R_t \bar{x}_t$, with $R_t = I - V_t V_t^{\top}$ denoting the residual projector of $M_t$.
\end{theorem}
\begin{proof}
Since the principal directions are orthonormal, $R_t$ satisfies $R_t^{\top} R_t = R_t$, and the anomaly score of $M_t$ in Equation~\ref{eq:model_score} is thus a quadratic form of the centered data point,
\begin{equation}
AS_t(x_i) = \| R_t (x_i - \bar{x}_t) \|_2^2 = x_i^{\top} R_t x_i - 2 (R_t \bar{x}_t)^{\top} x_i + \bar{x}_t^{\top} R_t \bar{x}_t .
\label{eq:single_expanded}
\end{equation}
Taking the weighted sum over the models and collecting the terms of the same order in $x_i$ gives Equation~\ref{eq:quad_score}, where the three summations do not depend on $x_i$.
\end{proof}

The $T$ models are thereby replaced with the coefficients $C$, $q$, and $s$, making the inference cost independent of $T$.

The quadratic form is also rewritten as a distance in the input space by completing the square,
\begin{equation}
AS(x_i) = (x_i - x^{\ast})^{\top} C (x_i - x^{\ast}) + \gamma ,
\label{eq:centered_form}
\end{equation}
where $x^{\ast} = -C^{\dagger} q$ with the pseudoinverse $C^{\dagger}$ of $C$, and $\gamma = s - q^{\top} C^{\dagger} q$ is constant across the data points. Every eigenvalue of $C$ lies in $[0,1]$, since $u^{\top} C u = \sum_{t} \alpha_t \, u^{\top} R_t u \in [0,1]$ for any unit vector $u$, where each $R_t$ is a projector and the model weights are nonnegative with $\sum_{t=1}^{T} \alpha_t = 1$. The quadratic term is thus nonnegative, and \algname{} is accordingly interpreted as a weighted squared distance from $x^{\ast}$, where each direction is penalized in proportion to how much the latent spaces fail to account for it.

\begin{table*}[t]
\centering
\caption{Average AUROC and AUPRC over five runs on the 57 datasets from ADBench~\cite{adbench}. All the values are in \%, where the best is in bold and the second best is underlined. A standard deviation of $0.00$ indicates a deterministic method. FB denotes FeatureBagging~\cite{featurebagging}, RN denotes RandNet~\cite{RandNet}, and RPCA denotes Robust PCA~\cite{robustpca}. $^{\dagger}$RandNet and BAE belong to both the Ensemble and Dimensionality Reduction categories.}
\vspace{-0.2cm}
\label{tbl:averaged_performance}
\resizebox{\textwidth}{!}{
\setlength{\tabcolsep}{3pt}
\begin{tabular}{l|ccc|ccccccc|ccccc|c}
\toprule
& \multicolumn{3}{c|}{\textbf{Classical}}
& \multicolumn{7}{c|}{\textbf{Ensemble}}
& \multicolumn{5}{c|}{\textbf{Dimensionality Reduction}}
& \multicolumn{1}{c}{\textbf{Ours}} \\
\cmidrule(lr){2-4}
\cmidrule(lr){5-11}
\cmidrule(lr){12-16}
\cmidrule(lr){17-17}
\textbf{Metric}
& kNN & LOF & MCD
& FB & iForest & LODA & DIF & ADERH & RN$^{\dagger}$ & BAE$^{\dagger}$
& PCC & RPCA & VAE & REPEN & DDAE
& \textbf{\algname{}} \\
\midrule
AUROC
& \begin{tabular}[c]{@{}c@{}}70.49\\{\scriptsize ($\pm$0.00)}\end{tabular}
& \begin{tabular}[c]{@{}c@{}}63.99\\{\scriptsize ($\pm$0.00)}\end{tabular}
& \begin{tabular}[c]{@{}c@{}}\textul{75.08}\\{\scriptsize ($\pm$0.51)}\end{tabular}
& \begin{tabular}[c]{@{}c@{}}63.92\\{\scriptsize ($\pm$0.39)}\end{tabular}
& \begin{tabular}[c]{@{}c@{}}73.98\\{\scriptsize ($\pm$0.22)}\end{tabular}
& \begin{tabular}[c]{@{}c@{}}73.55\\{\scriptsize ($\pm$0.33)}\end{tabular}
& \begin{tabular}[c]{@{}c@{}}71.67\\{\scriptsize ($\pm$0.18)}\end{tabular}
& \begin{tabular}[c]{@{}c@{}}73.64\\{\scriptsize ($\pm$0.12)}\end{tabular}
& \begin{tabular}[c]{@{}c@{}}67.44\\{\scriptsize ($\pm$0.09)}\end{tabular}
& \begin{tabular}[c]{@{}c@{}}67.15\\{\scriptsize ($\pm$0.69)}\end{tabular}
& \begin{tabular}[c]{@{}c@{}}71.84\\{\scriptsize ($\pm$0.00)}\end{tabular}
& \begin{tabular}[c]{@{}c@{}}74.44\\{\scriptsize ($\pm$0.00)}\end{tabular}
& \begin{tabular}[c]{@{}c@{}}70.92\\{\scriptsize ($\pm$0.35)}\end{tabular}
& \begin{tabular}[c]{@{}c@{}}73.82\\{\scriptsize ($\pm$0.72)}\end{tabular}
& \begin{tabular}[c]{@{}c@{}}72.02\\{\scriptsize ($\pm$0.32)}\end{tabular}
& \begin{tabular}[c]{@{}c@{}}\textbf{75.76}\\{\scriptsize ($\pm$0.00)}\end{tabular} \\
AUPRC
& \begin{tabular}[c]{@{}c@{}}28.42\\{\scriptsize ($\pm$0.00)}\end{tabular}
& \begin{tabular}[c]{@{}c@{}}20.65\\{\scriptsize ($\pm$0.00)}\end{tabular}
& \begin{tabular}[c]{@{}c@{}}34.15\\{\scriptsize ($\pm$0.51)}\end{tabular}
& \begin{tabular}[c]{@{}c@{}}20.37\\{\scriptsize ($\pm$0.32)}\end{tabular}
& \begin{tabular}[c]{@{}c@{}}33.66\\{\scriptsize ($\pm$0.40)}\end{tabular}
& \begin{tabular}[c]{@{}c@{}}33.38\\{\scriptsize ($\pm$0.41)}\end{tabular}
& \begin{tabular}[c]{@{}c@{}}28.64\\{\scriptsize ($\pm$0.50)}\end{tabular}
& \begin{tabular}[c]{@{}c@{}}33.62\\{\scriptsize ($\pm$0.19)}\end{tabular}
& \begin{tabular}[c]{@{}c@{}}29.51\\{\scriptsize ($\pm$0.10)}\end{tabular}
& \begin{tabular}[c]{@{}c@{}}28.75\\{\scriptsize ($\pm$0.29)}\end{tabular}
& \begin{tabular}[c]{@{}c@{}}32.61\\{\scriptsize ($\pm$0.00)}\end{tabular}
& \begin{tabular}[c]{@{}c@{}}32.32\\{\scriptsize ($\pm$0.00)}\end{tabular}
& \begin{tabular}[c]{@{}c@{}}32.71\\{\scriptsize ($\pm$0.49)}\end{tabular}
& \begin{tabular}[c]{@{}c@{}}\textul{35.03}\\{\scriptsize ($\pm$0.24)}\end{tabular}
& \begin{tabular}[c]{@{}c@{}}31.73\\{\scriptsize ($\pm$0.30)}\end{tabular}
& \begin{tabular}[c]{@{}c@{}}\textbf{35.65}\\{\scriptsize ($\pm$0.00)}\end{tabular} \\
\bottomrule
\end{tabular}}
\vspace{-0.2cm}
\end{table*}

\subsection{Complexity Analysis}
\label{sec:complexity}
\begin{theorem}
\label{thm:complexity}
Given $n$ data points, $d$ input dimensions, the maximum dimensionality $k$ of the latent spaces, and $T$ models, the time complexity of constructing the ensemble is
$\mathcal{O}\left(T(nd^2+d^3+n\log n)\right).$
\end{theorem}
\vspace*{-0.3cm}
\begin{proof}
The time complexity for fitting a weighted PCA is $\mathcal{O}(n d^2 + d^3)$, where $\mathcal{O}(n d^2)$ is for constructing the weighted covariance matrix and $\mathcal{O}(d^3)$ is for its eigendecomposition. That for regulating the boosting is $\mathcal{O}(n d k + n \log n)$, where $\mathcal{O}(n d k)$ is for the latent representations, reconstruction errors, and \textit{latent contribution score}, $\mathcal{O}(n \log n)$ is for sorting the data points in \textit{contribution-aware filtering}, and $\mathcal{O}(n)$ is for \textit{reliability-aware weighting}. Since $k \le d$, the total time complexity over $T$ models is $\mathcal{O}(T(n d^2 + d^3 + n \log n))$.
\end{proof}
\begin{theorem}
\label{thm:inference}
Under the notation of Theorem~\ref{thm:complexity}, the ensemble inference takes $\mathcal{O}(T n d k)$ time and $\mathcal{O}(T d k)$ space, whereas the LEC takes $\mathcal{O}(n d^2)$ time and $\mathcal{O}(d^2)$ space.
\end{theorem}
\vspace*{-0.3cm}
\begin{proof}
With the ensemble, each model scores a data point in $\mathcal{O}(d k)$ time by projecting it onto the latent space and reconstructing it, and requires $\mathcal{O}(d k)$ space to retain its principal directions and mean. These amount to $\mathcal{O}(T n d k)$ time and $\mathcal{O}(T d k)$ space over $n$ data points and $T$ models. With the LEC, scoring a data point takes $\mathcal{O}(d^2)$ time, dominated by the quadratic term $x_i^{\top} C x_i$, or $\mathcal{O}(n d^2)$ over $n$ data points, and retaining $C$, $q$, and $s$ requires $\mathcal{O}(d^2)$ space.
\end{proof}
The coefficients $C$, $q$, and $s$ are derived in $\mathcal{O}(T d^2 k)$ once the ensemble is constructed, and the inference with the LEC is thereafter independent of the number of models.
\section{Experiments}
\label{sec:experiment}
We conducted thorough experiments to answer the following research questions:
\begin{itemize}[leftmargin=10pt, noitemsep]
\vspace{-0.1cm}
    \item \textbf{Q1.} Does \algname{} achieve higher average anomaly detection performance than state-of-the-art methods? (Section~\ref{sec:overall_performance})
    \item \textbf{Q2.} Is each component employed in \algname{} effective
    in improving the accuracy? (Section~\ref{sec:ablation_study})
    \item \textbf{Q3.} Does \algname{} construct a more diverse ensemble than the other ensemble methods, and how is the resulting ensemble interpreted? (Section~\ref{sec:ensemble_diversity})
    \item \textbf{Q4.} How efficient is \algname{} in constructing an ensemble and inferring anomaly scores?
    (Section~\ref{sec:efficiency})
    \item \textbf{Q5.} Is \algname{} robust to the variation of its own
    hyperparameter values? (Section~\ref{sec:parameter})
\vspace{-0.1cm}
\end{itemize}

\subsection{Experiment Setup}
\subsubsection{\textbf{Datasets}} We used the 57 datasets in ADBench~\cite{adbench}, comprising 47 tabular datasets and five datasets each from image and text data. They span diverse domains, including the web~\cite{webdata}. All methods used the same precomputed ResNet18~\cite{ResNet} and BERT~\cite{BERT} embeddings for image and text data, respectively. Min-max scaling was applied to all datasets.
\subsubsection{\textbf{Baselines}} We compared \algname{} with 15 unsupervised anomaly detection algorithms in three categories:
\begin{itemize}[leftmargin=10pt, noitemsep]
\item Classical methods: kNN~\cite{knn}, LOF~\cite{LOF}, and MCD~\cite{MCD}.
\item Ensemble methods: FeatureBagging~\cite{featurebagging}, iForest~\cite{IF}, LODA~\cite{loda}, DIF~\cite{DIF}, ADERH~\cite{ADERH}, RandNet~\cite{RandNet}$^\dagger$, and BAE~\cite{BAE}$^\dagger$.
\item Dimensionality reduction methods: PCC~\cite{ShyuPCA}, Robust PCA~\cite{robustpca}, VAE~\cite{VAE}, REPEN~\cite{REPEN}, and DDAE~\cite{DDAE}.
\end{itemize}
All methods were evaluated using AUROC and AUPRC over five runs, and the mean and standard deviation were reported.
\subsubsection{\textbf{Configuration}}
We used the PyOD~\cite{pyod} implementations where available and otherwise implemented the algorithms following their original papers, with their hyperparameters set to the default or reported values. The same hyperparameter settings were used for \algname{} across all datasets. The reliability parameter $\rho$ was selected via grid search based on the mean AUROC across the benchmark datasets, and a single value was used for all datasets. The remaining hyperparameters were set heuristically. A sensitivity analysis of all hyperparameters is provided in Section~\ref{sec:parameter}.

\subsection{Overall Performance (Q1)}
\label{sec:overall_performance}
Table~\ref{tbl:averaged_performance} compares \algname{} with 15 baselines. \algname{} achieved the highest average AUROC and AUPRC of \textbf{75.76\%} and \textbf{35.65\%}, respectively, with no variation across five runs. It also achieved the best average ranks of 6.42 in AUROC and 6.39 in AUPRC. Among the baselines, MCD achieved the highest average AUROC, REPEN achieved the highest average AUPRC, and Robust PCA achieved the best average rank. Using two-sided Wilcoxon signed-rank tests with Holm correction, \algname{} significantly outperformed eight of the 15 baselines in AUROC and five in AUPRC. Under the same tests, MCD, REPEN, and Robust PCA recorded significant wins only against LOF and FeatureBagging, the two lowest-ranked baselines.

\begin{table}[t]
\centering
\caption{Ablation study results on 57 datasets. All the values are in \%, and the drops are relative to \algname{}. \textit{Single PCA} is a single PCA model fitted with the same configurations as \algname{}, \textit{w/o Filter} removes \textit{contribution-aware filtering}, \textit{w/o Reliability} removes \textit{reliability-aware weighting}, and \textit{w/o Both} removes both components.}
\vspace{-0.3cm}
\label{tab:ablation}
\resizebox{\columnwidth}{!}{
{\setlength{\tabcolsep}{4pt}
\begin{tabular}{@{}l|c|cccc@{}}
\toprule
\textbf{Metric}
& \textbf{\algname{}}
& \textit{Single PCA}
& \textit{w/o Filter}
& \textit{w/o Reliability}
& \textit{w/o Both} \\
\midrule
AUROC
& \makecell{\textbf{75.76}}
& \makecell{72.79\\{\small(\textcolor{red}{$\downarrow$} 3.92\%)}}
& \makecell{73.48\\{\small(\textcolor{red}{$\downarrow$} 3.01\%)}}
& \makecell{73.32\\{\small(\textcolor{red}{$\downarrow$} 3.22\%)}}
& \makecell{70.30\\{\small(\textcolor{red}{$\downarrow$} 7.21\%)}} \\
AUPRC
& \makecell{\textbf{35.65}}
& \makecell{29.27\\{\small(\textcolor{red}{$\downarrow$} 17.90\%)}}
& \makecell{32.02\\{\small(\textcolor{red}{$\downarrow$} 10.18\%)}}
& \makecell{31.44\\{\small(\textcolor{red}{$\downarrow$} 11.81\%)}}
& \makecell{26.33\\{\small(\textcolor{red}{$\downarrow$} 26.14\%)}} \\
\bottomrule
\end{tabular}
}}
\end{table}

\subsection{Ablation Study (Q2)}
\label{sec:ablation_study}
We conducted ablation studies on the two key components of \algname{} and included \textit{Single PCA} for comparison. Table~\ref{tab:ablation} reports the results. 

By constructing an ensemble, \algname{} improved the AUROC and AUPRC of \textit{Single PCA} from 72.79\% and 29.27\% to 75.76\% and 35.65\%. Considering that \textit{Single PCA} would rank 7th in AUROC and 11th in AUPRC among the 15 baselines in Table~\ref{tbl:averaged_performance}, the improvement brought by \algname{} is substantial.
\textit{w/o Filter} disables \textit{contribution-aware filtering}. Its AUPRC dropped to 32.02\%, indicating that a few dominant data points still biased the latent spaces even though reliability-aware weighting still accounted for the shared structure of normality.
\textit{w/o Reliability} instead disables \textit{reliability-aware weighting}. Its AUPRC dropped to 31.44\%, even lower than that of \algname{} with a smaller $N$, indicating that boosting focused on data points whose contributions were not supported by the shared structure of normality.
\textit{w/o Both} disables both components, so that boosting relies solely on the reconstruction error. Its AUPRC generally decreased as $N$ increased, reaching 26.33\% at $N=10$ and remaining below that of \textit{Single PCA}. The resulting relative drop of 26.14\% exceeds the sum of the relative drops caused by removing each component alone, indicating that the two components jointly contribute to the effectiveness of unsupervised boosting.

The effect of the square root applied to the model confidence $\beta_t$ was additionally examined. Replacing it with the original form $\beta_t = \epsilon_t/(1-\epsilon_t)$ while keeping all other settings unchanged reduced the AUROC and AUPRC to 73.81\% and 33.12\%, corresponding to relative drops of 2.57\% and 7.10\%, respectively.

\subsection{Ensemble Analysis (Q3)}
\label{sec:ensemble_diversity}
\begin{table}[t]
\centering
\caption{Accuracy and diversity of the dimensionality reduction-based ensemble methods. Accuracy is over the 57 datasets, and diversity over the 56 excluding \textsf{speech}, where \algname{} builds a single model. AUROC and AUPRC are in \%, and diversity is on a 0--1 scale.}
\vspace{-0.3cm}
\label{tab:diversity}
\resizebox{\columnwidth}{!}{
{\setlength{\tabcolsep}{5pt}
\begin{tabular}{@{}l|ccc@{}}
\toprule
\textbf{Metric}
& BAE~\cite{BAE}
& RandNet~\cite{RandNet}
& \textbf{\algname{}} \\
\midrule
AUROC
& 67.15 ($\pm$0.69)
& 67.44 ($\pm$0.09)
& \textbf{75.76 ($\pm$0.00)} \\
AUPRC
& 28.75 ($\pm$0.29)
& 29.51 ($\pm$0.10)
& \textbf{35.65 ($\pm$0.00)} \\
Diversity
& 0.1764 ($\pm$0.0031)
& 0.2493 ($\pm$0.0042)
& \textbf{0.4296 ($\pm$0.0000)} \\
\bottomrule
\end{tabular}}}
\end{table}

\subsubsection{\textbf{Kendall's Tau Diversity}}
We adopted the diversity measure used by BAE~\cite{BAE}, which compared its diversity with that of RandNet~\cite{RandNet} in the same manner, and quantified the diversity of an ensemble of $K$ models as
\begin{equation}
D = 1 - \frac{2}{K(K-1)} \sum_{t<t'} \kappa_b\big((AS_{t,i})_{i=1}^n, (AS_{t',i})_{i=1}^n\big),
\end{equation}
where $K$ is the number of models used to compute $D$, $AS_{t,i}$ is the anomaly score assigned by $M_t$ to $x_i$, and $\kappa_b$ is the Kendall tau-b coefficient, a correlation measure between two rankings. A lower diversity $D$ indicates that the members produce more similar rankings, while a higher $D$ indicates that they reach different judgments. 

Table~\ref{tab:diversity} shows the diversity of the three methods, and \algname{} recorded a substantially higher average diversity of 0.4296 compared to BAE and RandNet.
RandNet attained higher diversity than BAE by randomizing the connection structures of its autoencoders. However, this diversity is induced independently of what the preceding models have failed to represent, and is thus not guided toward the uncaptured normality in the data. In contrast, \algname{} attained higher diversity while also providing higher performance.

\subsubsection{\textbf{Latent Space Analysis}}
\label{sec:lsa}
This section directly compares the latent spaces within the ensemble of \algname{} on the \textsf{skin} dataset~\cite{skin}, whose input space is three-dimensional and thus allows the latent spaces to be visualized in it directly. The difference between two latent spaces is measured by the principal angles $\theta_i = \cos^{-1}\sigma_i(V_s^\top V_t)$ between them~\cite{p_angle}, where $\sigma_i(\cdot)$ denotes the $i$-th largest singular value and a small $\theta_i$ indicates a closely aligned direction. We further measure how closely a single direction is aligned with all of the latent spaces at once, by the largest eigenvalue of
\begin{equation}
A = \frac{1}{K}\sum_{t=1}^{K} P_t, \qquad P_t = V_t V_t^\top .
\end{equation}

\begin{figure}[t]
\centering
\includegraphics[width=0.8\columnwidth]{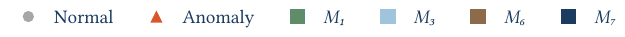}
\begin{subfigure}[b]{0.48\columnwidth}
\centering
\includegraphics[width=\linewidth]{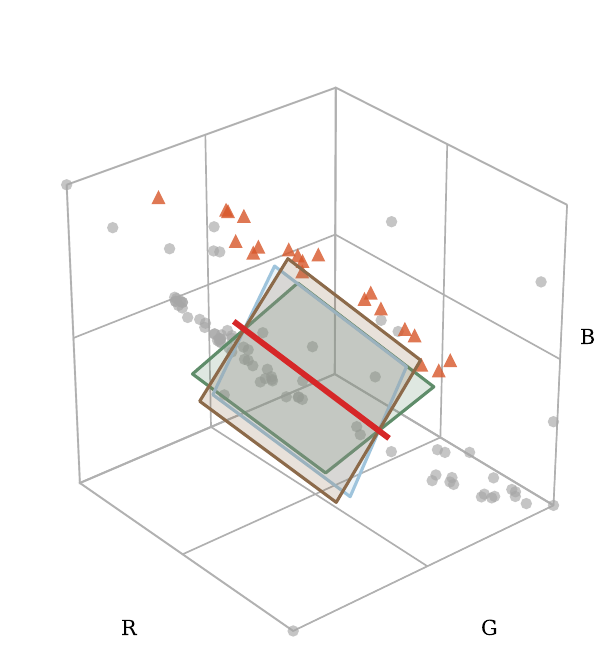}
\vspace{-0.30cm}
\caption{Three spaces overlaid.}
\label{fig:skin_overlap}
\end{subfigure}
\hfill
\begin{subfigure}[b]{0.48\columnwidth}
\centering
\includegraphics[width=\linewidth]{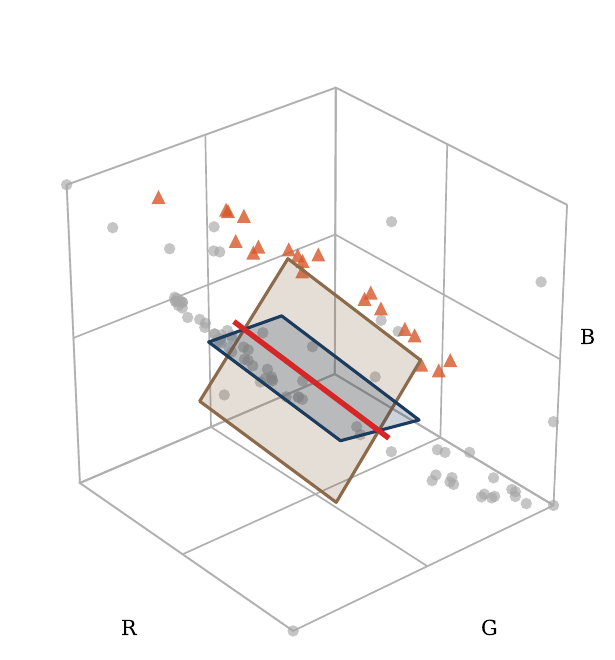}
\vspace{-0.30cm}
\caption{Two consecutive spaces.}
\label{fig:skin_rotate}
\end{subfigure}
\vspace{-0.30cm}
\caption{Latent spaces of \algname{} on \textsf{skin} dataset, spanned in the RGB space. The red line denotes the shared direction.}
\label{fig:skin}
\end{figure}

Over the nine latent spaces of the ensemble, $\lambda_{\max}(A)$ is $0.996$, and the corresponding direction deviates from each of them by at most $6.5^\circ$. Random subspaces matching the dimensionality of each latent space give a median of $0.833$. The direction in Figure~\ref{fig:skin_overlap}, along which the normal points are distributed, can thus be interpreted as the \textit{shared structure} that \textit{reliability-aware weighting} builds on.

The remaining directions, on the other hand, differ across the models. $\theta_2$ ranges from $2.5^\circ$ to $88.5^\circ$, and each model thereby captures a different aspect of normality through the rotation of the other axis. Figure~\ref{fig:skin_rotate} shows the case of $M_6$ and $M_7$, whose latent spaces are nearly orthogonal with $\theta_2$ of $88.5^\circ$.

\subsubsection{\textbf{LEC Interpretation}} We compressed the ensemble constructed by \algname{} on the \textsf{skin} dataset~\cite{skin} into the \textit{lossless ensemble compression} (LEC) in Section~\ref{sec:interpretation}, and analyzed the coefficent $C$ to interpret the ensemble as a whole. The \textsf{skin} dataset consists of RGB pixels, where the skin-colored ones are the anomalies while the others are the normal ones. The dominant direction of $C$, which receives the largest weight in the anomaly score, is $(-0.490, 0.813, -0.316)^\top$, contrasting the green channel with the red and blue ones, and its eigenvalue is $0.8555$, indicating that the ensemble is the most sensitive to a deviation along this direction.

This reveals that \algname{} performs the detection through a soft projection, unlike a single PCA. A single PCA divides the directions into those spanning the principal subspace and those left in the residual subspace, and thus either discards a direction entirely or retains it entirely. \algname{}, in contrast, weights every direction by the corresponding eigenvalue of $C$, which lies between zero and one and measures how much the latent spaces as a whole fail to account for that direction. On the \textsf{skin} dataset, the two chromatic directions receive the eigenvalues of $0.8555$ and $0.2449$, whereas the shared direction above receives only $0.0028$, lying within $1.11^\circ$ of the minimum-eigenvalue direction of $C$. A deviation along the achromatic axis is therefore hardly penalized, and the anomaly score rests almost entirely on the chroma of a data point.

\subsection{Efficiency Analysis (Q4)}
\label{sec:efficiency}
We implemented \algname{} on both CPU and GPU and compared it with CPU-based baselines on the CPU and GPU-based baselines on the GPU. Because several baselines had prohibitive runtimes, evaluating all 57 datasets was infeasible; we therefore measured training time, inference time, and memory usage on nine representative datasets spanning a wide range of sample sizes and dimensionalities.

\begin{figure}[t]
    \centering
    \begin{subfigure}[b]{0.48\columnwidth}
        \centering
        \includegraphics[width=\textwidth]{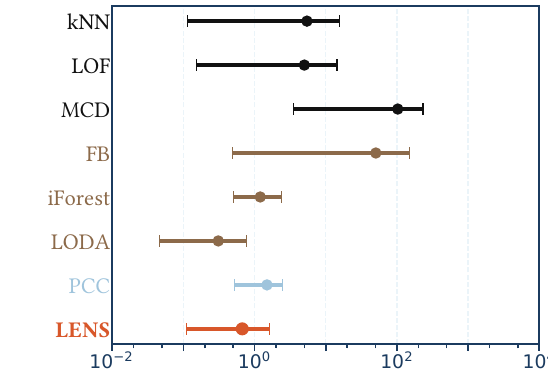}
        \vspace{-0.5cm}
        \caption{Training time (CPU).}
        \label{fig:efficiency_train_time_cpu}
    \end{subfigure}
    \hfill
    \begin{subfigure}[b]{0.48\columnwidth}
        \centering
        \includegraphics[width=\textwidth]{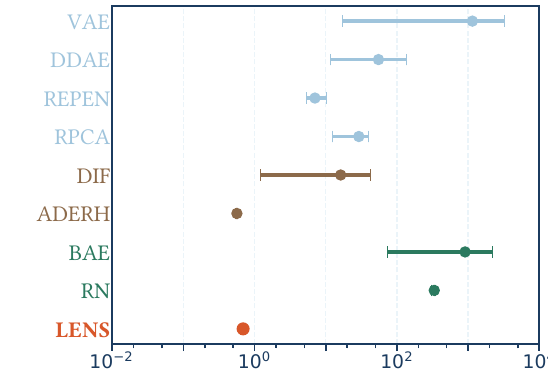}
                \vspace{-0.5cm}
        \caption{Training time (GPU).}
        \label{fig:efficiency_train_time_gpu}
    \end{subfigure}
    \vspace{0.1cm}
    \begin{subfigure}[b]{0.48\columnwidth}
        \centering
        \includegraphics[width=\textwidth]{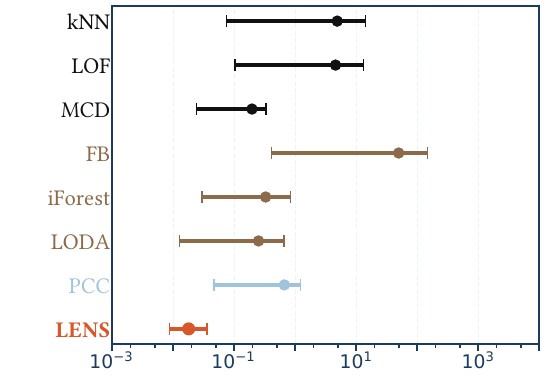}
                \vspace{-0.5cm}
        \caption{Inference time (CPU).}
        \label{fig:efficiency_infer_time_cpu}
    \end{subfigure}
    \hfill
    \begin{subfigure}[b]{0.48\columnwidth}
        \centering
        \includegraphics[width=\textwidth]{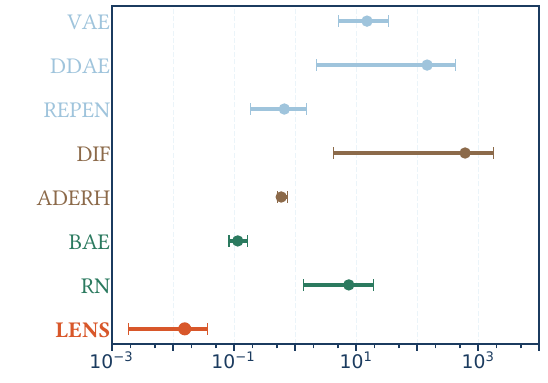}
                \vspace{-0.5cm}
        \caption{Inference time (GPU).}
        \label{fig:efficiency_infer_time_gpu}
    \end{subfigure}
    \vspace{0.1cm}
    \begin{subfigure}[b]{\columnwidth}
        \centering
        \includegraphics[width=\textwidth]{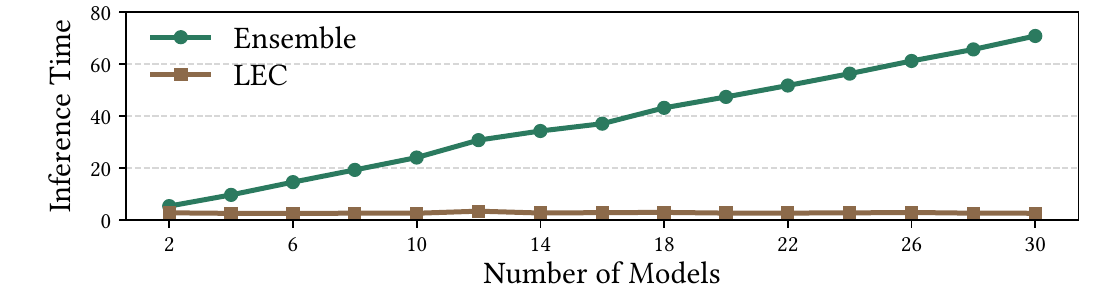}
            \vspace{-0.6cm}
        \caption{Inference time (ms) of \algname{} over the ensemble size.}
        \label{fig:pool_vs_quad}
            \vspace{-0.2cm}
    \end{subfigure}
    \vspace{-0.5cm}
    \caption{Training and inference times of \algname{} and the baselines on nine datasets, averaged over three independent runs. Robust PCA~\cite{robustpca} is excluded from \ref{fig:efficiency_infer_time_gpu} because it has no separate inference stage. In \ref{fig:pool_vs_quad}, \textit{Ensemble} scores data points using the individual models, whereas \textit{LEC} evaluates the quadratic scoring function in Theorem~\ref{thm:quad}.}
    \label{fig:efficiency}
\end{figure}

Figure~\ref{fig:efficiency} reports the timing results. Summed over the nine datasets, \algname{} took 6.0\,s for training and 0.16\,s for inference on the CPU, and 6.2\,s and 0.047\,s on the GPU. By comparison, MCD~\cite{MCD} took 924.6\,s and 1.76\,s on the CPU, and REPEN~\cite{REPEN} took 63.5\,s and 1.99\,s on the GPU. \algname{} also had the lowest average inference memory usage among all compared methods on both CPU and GPU. 

Figure~\ref{fig:pool_vs_quad} shows that inference time grew linearly with ensemble size when the models were executed individually, whereas inference with LEC remained at approximately 2.9\,ms regardless of ensemble size, consistent with Theorem~\ref{thm:inference}. With 30 models, LEC was $26.1\times$ faster. Detailed timings and memory measurements are provided in Section~D of the supplementary material on our website.

\subsection{Parameter Sensitivity (Q5)}
\label{sec:parameter}

\begin{figure}[t]
    \centering
        \vspace{-0.3cm}
    \includegraphics[width=0.6\columnwidth]{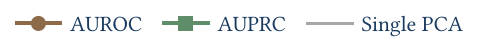}
    \vspace{-0.1cm}
    \begin{subfigure}[b]{0.48\columnwidth}
        \centering
        \includegraphics[width=\textwidth]{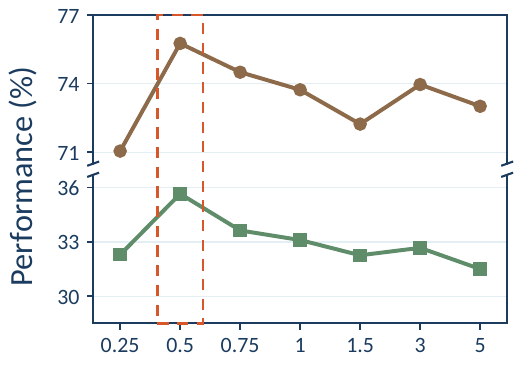}
        \vspace{-0.5cm}
        \caption{Reliability scale $\rho$.}
        \label{fig:sensitivity_rho}
    \end{subfigure}
    \hfill
    \begin{subfigure}[b]{0.48\columnwidth}
        \centering
        \includegraphics[width=\textwidth]{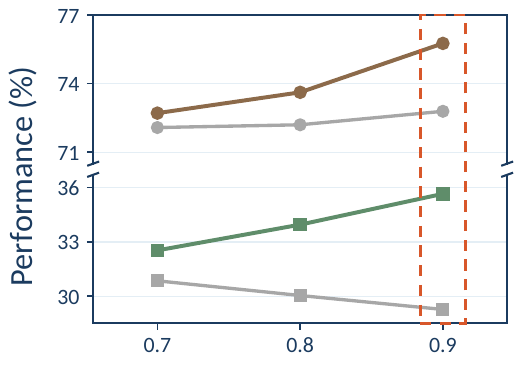}
        \vspace{-0.5cm}
        \caption{Explained variance $r$.}
        \label{fig:sensitivity_r}
    \end{subfigure}
    \begin{subfigure}[b]{0.48\columnwidth}
        \centering
        \includegraphics[width=\textwidth]{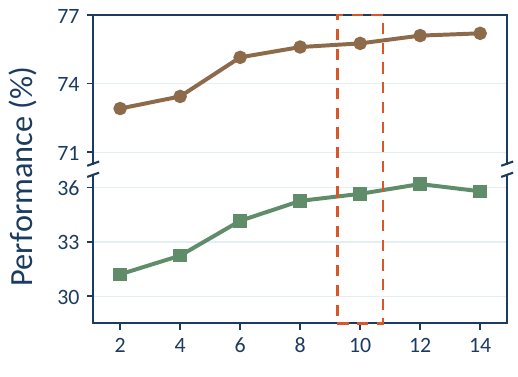}
        \vspace{-0.5cm}
        \caption{Number of models $N$.}
        \label{fig:sensitivity_N}
    \end{subfigure}
    \hfill
    \begin{subfigure}[b]{0.48\columnwidth}
        \centering
        \includegraphics[width=\textwidth]{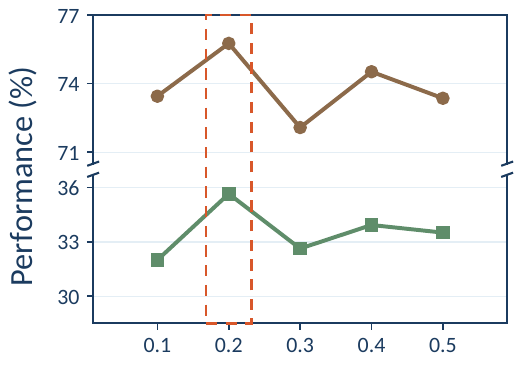}
        \vspace{-0.5cm}
        \caption{Filtering ratio $\tau$.}
        \label{fig:sensitivity_tau}
    \end{subfigure}
    \vspace{-0.25cm}
    \caption{Parameter sensitivity results of \algname{}. The red dashed box indicates the default settings.}
        \label{fig:sensitivity}
\end{figure}

We conducted a sensitivity analysis on the four hyperparameters of \algname{}. Figure~\ref{fig:sensitivity} shows that performance either peaks at the default values or levels off near them. As shown in Figure~\ref{fig:sensitivity_rho}, performance peaked at the default value $\rho=0.5$. The parameter $\rho$ controls how sharply the reliability weight decreases as the magnitude of the relative change in a data point’s latent contribution score increases. A smaller $\rho$ makes the decay steeper, so that even data points with moderate changes are strongly downweighted. A larger $\rho$ keeps the reliability weights close to one, with performance approaching that of \textit{w/o Reliability} in Table~\ref{tab:ablation}. As shown in Figure~\ref{fig:sensitivity_r}, the ensemble benefited from a larger $r$, whereas a smaller $r$ was favorable for \textit{Single PCA}, which learns normality more conservatively. Retaining more principal directions may allow each latent space to capture directions omitted by preceding spaces. As shown in Figure~\ref{fig:sensitivity_N}, AUPRC increased only marginally from 35.26\% at $N=8$ to 35.65\% at $N=10$ and 35.79\% at $N=14$, indicating limited gains from adding more models. As shown in Figure~\ref{fig:sensitivity_tau}, average performance peaked at $\tau=0.2$, which we therefore recommend as the default. Larger values all yielded lower average AUPRC, suggesting that more aggressive filtering may discard useful information.

\smallskip
\section{Conclusion}
\label{sec:conclusion}
This paper proposed \algname{}, a UAD framework that constructs a boosting ensemble of PCA latent spaces to capture normality missed by a single latent space. To regulate error-driven boosting, \algname{} quantifies each point's potential contribution using its squared Mahalanobis distance in the latent space. Normalizing these distances across all data points yields the \textit{latent contribution score}, which guides \textit{contribution-aware filtering} and \textit{reliability-aware weighting} to capture the shared structure of normality. In the experiments, \algname{} achieved the highest average AUROC and AUPRC while training quickly and attaining the fastest inference and the lowest average inference memory usage on both CPU and GPU.

Although the ensemble captures complementary linear structures, the PCA backbone limits its ability to capture strongly nonlinear normality. Future work will explore contribution-guided boosting with autoencoders and build on the efficiency of \algname{} for streaming in online web applications.
\section*{Acknowledgments}
This work was partly supported by the Institute of Information \& Communications Technology Planning \& Evaluation (IITP) (IITP-2027-RS-2020-II201819(10\%), IITP-2027-RS-2024-00436857(30\%), IITP-2027-RS-2025-02304828(30\%)) funded by the Korea government (MSIT), and the Korea Institutes of Police Technology (KIPoT) (RS-2025-02218280(30\%)) funded by the Korean National Police Agency.
\section*{Ethical Consideration}
This paper proposes an unsupervised anomaly detection method. When such a method is deployed in a real-world application, however, incorrect predictions may bring about adverse consequences to users. A false negative is of particular concern: an actual anomaly that receives a low anomaly score may remain buried among normal data and pass unnoticed, so that a failure in a system of interest may be left unaddressed until it grows into substantial harm. Unlike a false positive, which may be revealed once the flagged data point is examined, such a silent miss leaves no trace that invites further inspection. Accordingly, the anomaly scores produced by unsupervised anomaly detection methods, including the proposed one, should not be used as the sole basis for a critical decision. Instead, the proposed method is intended to serve as an auxiliary signal that guides further investigation, and in practice, domain-specific validation and review by human experts should be incorporated so as to mitigate detection errors and their potential negative impacts.
\balance
\bibliographystyle{ACM-Reference-Format}
\bibliography{Reference}

@article{AnomalySurvey,
  author = {Chandola, Varun and Banerjee, Arindam and Kumar, Vipin},
  title = {Anomaly detection: A survey},
  journal = {ACM Computing Surveys},
  year = {2009},
  volume = {41},
  number = {3},
  pages = {1--58},
  publisher = {ACM New York, NY, USA},
}

@article{deepadreview,
  author = {Pang, Guansong and Shen, Chunhua and Cao, Longbing and van den Hengel, Anton},
  title = {Deep learning for anomaly detection: A review},
  journal = {ACM Computing Surveys},
  year = {2021},
  volume = {54},
  number = {2},
  pages = {1--38},
  publisher = {ACM New York, NY, USA},
}

@article{NetworkADSurvey,
  author = {Wang, Song and Balarezo, Juan Fernando and Kandeepan, Sithamparanathan and Al-Hourani, Akram and Chavez, Karina Gomez and Rubinstein, Benjamin},
  title = {Machine Learning in Network Anomaly Detection: A Survey},
  journal = {IEEE Access},
  year = {2021},
  volume = {9},
  pages = {152379--152396},
}

@article{SpamSurvey,
  author = {Meng, Guozhu and Liu, Yang and Zhang, Jie and Pokluda, Alexander and Boutaba, Raouf},
  title = {Collaborative Security: A Survey and Taxonomy},
  journal = {ACM Computing Surveys},
  year = {2015},
  volume = {48},
  number = {1},
  articleno = {1},
  numpages = {42},
  publisher = {ACM New York, NY, USA}
}

@article{FakeNewsSurvey,
  author = {Zhou, Xinyi and Zafarani, Reza},
  title = {A survey of fake news: Fundamental theories, detection methods, and opportunities},
  journal = {ACM Computing Surveys},
  year = {2020},
  volume = {53},
  number = {5},
  pages = {1--40},
  publisher = {ACM New York, NY, USA},
}

@article{SocialNetworkADSurvey,
  author={Xing, Ling and Li, Shiyu and Zhang, Qi and Wu, Honghai and Ma, Huahong and Zhang, Xiaohui},
  title = {A Survey on Social Network's Anomalous Behavior Detection},
  journal = {Complex \& Intelligent Systems},
  year = {2024},
  volume = {10},
  pages = {5917--5932},
}

@article{PCA,
  author = {Jackson, J Edward and Mudholkar, Govind S},
  title = {Control procedures for residuals associated with principal component analysis},
  journal = {Technometrics},
  year = {1979},
  volume = {21},
  number = {3},
  pages = {341--349},
  publisher = {Taylor \& Francis},
}

@article{PCAAE,
  author = {Pierre Baldi and Kurt Hornik},
  title = {Neural networks and principal component analysis: Learning from examples without local minima},
  journal = {Neural Networks},
  year = {1989},
  volume = {2},
  number = {1},
  pages = {53--58}
}

@article{adaboost,
  author = {Freund, Yoav and Schapire, Robert E},
  title = {A decision-theoretic generalization of on-line learning and an application to boosting},
  journal = {Journal of Computer and System Sciences},
  year = {1997},
  volume = {55},
  number = {1},
  pages = {119--139},
  publisher = {Elsevier},
}

@inproceedings{adaboost.r,
  author = {Drucker, Harris},
  title = {Improving regressors using boosting techniques},
  booktitle = {ICML},
  year = {1997},
  pages = {107--115},
}

@article{p_angle,
  author = {Bj{\"o}rck, {\AA}ke and Golub, Gene H},
  title = {Numerical methods for computing angles between linear subspaces},
  journal = {Mathematics of Computation},
  year = {1973},
  volume = {27},
  number = {123},
  pages = {579--594},
}

@inproceedings{knn,
  author = {Ramaswamy, Sridhar and Rastogi, Rajeev and Shim, Kyuseok},
  title = {Efficient algorithms for mining outliers from large data sets},
  booktitle = {SIGMOD},
  year = {2000},
  pages = {427--438},
}

@inproceedings{LOF,
  author = {Breunig, Markus M and Kriegel, Hans-Peter and Ng, Raymond T and Sander, J{\"o}rg},
  title = {{LOF}: identifying density-based local outliers},
  booktitle = {SIGMOD},
  year = {2000},
  pages = {93--104},
}

@article{MCD,
  author = {Fauconnier, Cecile and Haesbroeck, Gentiane},
  title = {Outliers detection with the minimum covariance determinant estimator in practice},
  journal = {Statistical Methodology},
  year = {2009},
  volume = {6},
  number = {4},
  pages = {363--379},
  publisher = {Elsevier},
}

@inproceedings{ShyuPCA,
  author = {Shyu, Mei-Ling and Chen, Shu-Ching and Sarinnapakorn, Kanoksri and Chang, Liwu},
  title = {A Novel Anomaly Detection Scheme Based on Principal Component Classifier},
  booktitle = {IEEE Foundations and New Directions of Data Mining Workshop},
  year = {2003},
}

@article{robustpca,
  author = {Cand{\`e}s, Emmanuel J and Li, Xiaodong and Ma, Yi and Wright, John},
  title = {Robust principal component analysis?},
  journal = {Journal of the ACM},
  year = {2011},
  volume = {58},
  number = {3},
  pages = {1--37},
  publisher = {ACM New York, NY, USA},
}

@article{autoencoder,
  author = {Hinton, Geoffrey E and Salakhutdinov, Ruslan R},
  title = {Reducing the dimensionality of data with neural networks},
  journal = {Science},
  year = {2006},
  volume = {313},
  number = {5786},
  pages = {504--507},
  publisher = {American Association for the Advancement of Science},
}

@inproceedings{VAE,
  author = {Kingma, Diederik P and Welling, Max},
  title = {Auto-encoding variational {Bayes}},
  booktitle = {ICLR},
  year = {2014},
}

@inproceedings{DAGMM,
  author = {Zong, Bo and Song, Qi and Min, Martin Renqiang and Cheng, Wei and Lumezanu, Cristian and Cho, Daeki and Chen, Haifeng},
  title = {Deep Autoencoding {G}aussian Mixture Model for Unsupervised Anomaly Detection},
  booktitle = {ICLR},
  year = {2018},
}

@inproceedings{DDAE,
  author = {Sattarov, Timur and Schreyer, Marco and Borth, Damian},
  title = {Diffusion-Scheduled Denoising Autoencoders for Anomaly Detection in Tabular Data},
  booktitle = {KDD},
  year = {2025},
  pages = {2478--2489},
}

@inproceedings{REPEN,
  author = {Pang, Guansong and Cao, Longbing and Chen, Ling and Liu, Huan},
  title = {Learning Representations of Ultrahigh-dimensional Data for Random Distance-based Outlier Detection},
  booktitle = {KDD},
  year = {2018},
  pages = {2041--2050},
}

@inproceedings{DONUT,
  author = {Xu, Haowen and Chen, Wenxiao and Zhao, Nengwen and Li, Zeyan and Bu, Jiahao and Li, Zhihan and Liu, Ying and Zhao, Youjian and Pei, Dan and Feng, Yang and others},
  title = {Unsupervised anomaly detection via variational auto-encoder for seasonal {KPIs} in web applications},
  booktitle = {WWW},
  year = {2018},
  pages = {187--196},
}

@inproceedings{DONE,
  author = {Bandyopadhyay, Sambaran and N, Lokesh and Vivek, Saley Vishal and Murty, M Narasimha},
  title = {Outlier resistant unsupervised deep architectures for attributed network embedding},
  booktitle = {WSDM},
  year = {2020},
  pages = {25--33},
}

@inproceedings{ARCUS,
  author = {Yoon, Susik and Lee, Youngjun and Lee, Jae-Gil and Lee, Byung Suk},
  title = {Adaptive model pooling for online deep anomaly detection from a complex evolving data stream},
  booktitle = {KDD},
  year = {2022},
  pages = {2347--2357},
}

@inproceedings{IF,
  author = {Liu, Fei Tony and Ting, Kai Ming and Zhou, Zhi-Hua},
  title = {Isolation Forest},
  booktitle = {ICDM},
  pages={413--422},
  year = {2008},
}

@article{loda,
  author = {Pevn{\'y}, Tom{\'a}{\v{s}}},
  title = {{LODA}: Lightweight on-line detector of anomalies},
  journal = {Machine Learning},
  year = {2016},
  volume = {102},
  number = {2},
  pages = {275--304},
}

@inproceedings{featurebagging,
  author = {Lazarevic, Aleksandar and Kumar, Vipin},
  title = {Feature bagging for outlier detection},
  booktitle = {KDD},
  year = {2005},
  pages = {157--166},
}

@inproceedings{RandNet,
  author = {Chen, Jinghui and Sathe, Saket and Aggarwal, Charu and Turaga, Deepak},
  title = {Outlier detection with autoencoder ensembles},
  booktitle = {SDM},
  year = {2017},
  pages = {90--98},
  organization = {SIAM},
}

@inproceedings{BAE,
  author = {Sarvari, Hamed and Domeniconi, Carlotta and Prenkaj, Bardh and Stilo, Giovanni},
  title = {Unsupervised boosting-based autoencoder ensembles for outlier detection},
  booktitle = {PAKDD},
  year = {2021},
  pages = {91--103},
  organization = {Springer},
}

@article{DIF,
  author = {Xu, Hongzuo and Pang, Guansong and Wang, Yijie and Wang, Yongjun},
  title = {Deep isolation forest for anomaly detection},
  journal = {IEEE Transactions on Knowledge and Data Engineering},
  year = {2023},
  volume = {35},
  number = {12},
  pages = {12591--12604},
  publisher = {IEEE},
}

@inproceedings{ADERH,
  author = {Durani, Walid and Leiber, Collin and Durani, Khalid and Plant, Claudia and B{\"o}hm, Christian},
  title = {Anomaly Detection by an Ensemble of Random Pairs of Hyperspheres},
  booktitle = {NeurIPS},
  year = {2025},
  volume = {38}
}

@inproceedings{xgboost,
  author = {Chen, Tianqi and Guestrin, Carlos},
  title = {{XGBoost}: A scalable tree boosting system},
  booktitle = {KDD},
  year = {2016},
  pages = {785--794},
}

@inproceedings{catboost,
  author = {Prokhorenkova, Liudmila and Gusev, Gleb and Vorobev, Aleksandr and Dorogush, Anna Veronika and Gulin, Andrey},
  title = {{CatBoost}: unbiased boosting with categorical features},
  booktitle = {NeurIPS},
  year = {2018},
  volume = {31},
  pages = {6639--6649},
}

@inproceedings{adbench,
  author = {Han, Songqiao and Hu, Xiyang and Huang, Hailiang and Jiang, Minqi and Zhao, Yue},
  title = {{ADBench}: Anomaly detection benchmark},
  booktitle = {NeurIPS},
  year = {2022},
  volume = {35},
  pages = {32142--32159},
}

@inproceedings{ResNet,
  author = {He, Kaiming and Zhang, Xiangyu and Ren, Shaoqing and Sun, Jian},
  title = {Deep residual learning for image recognition},
  booktitle = {CVPR},
  year = {2016},
  pages = {770--778},
}

@inproceedings{BERT,
  author = {Devlin, Jacob  and Chang, Ming-Wei  and Lee, Kenton  and Toutanova, Kristina},
  title = {{BERT}: Pre-training of Deep Bidirectional Transformers for Language Understanding},
  booktitle = {{NAACL-HLT}},
  year = {2019},
  pages = {4171--4186}
}

@article{pyOD,
  author = {Zhao, Yue and Nasrullah, Zain and Li, Zheng},
  title = {{PyOD}: A {Python} toolbox for scalable outlier detection},
  journal = {Journal of Machine Learning Research},
  year = {2019},
  volume = {20},
  number = {96},
  pages = {1--7},
}

@misc{webdata,
  author = {Shebuti Rayana},
  title = {{ODDS} Library},
  year = {2016},
  institution = {Stony Brook University, Department of Computer Sciences},
  url = {https://shebuti.com/outlier-detection-datasets-odds/},
}

@misc{skin,
  author = {Emmott, Andrew and Das, Shubhomoy and Dietterich, Thomas and Fern, Alan and Wong, Weng-Keen},
  title = {A meta-analysis of the anomaly detection problem},
  year = {2015},
  url = {https://arxiv.org/abs/1503.01158},
  archivePrefix = {arXiv}
}
\end{document}